\PassOptionsToPackage{dvipsnames}{xcolor}
\documentclass[11pt,letterpaper]{style}

\usepackage[numbers,sort&compress]{natbib}
\usepackage{graphicx}
\usepackage{booktabs}
\usepackage{amsmath,amsfonts,amssymb}
\usepackage[capitalize]{cleveref}
\crefname{section}{Sec.}{Secs.}
\Crefname{section}{Section}{Sections}
\crefname{table}{Tab.}{Tabs.}
\Crefname{table}{Table}{Tables}
\crefname{appendix}{App.}{Apps.}
\Crefname{appendix}{Appendix}{Appendices}
\usepackage{float}
\usepackage{placeins}
\usepackage{fontawesome5}

\makeatletter
\DeclareRobustCommand\onedot{\futurelet\@let@token\@onedot}
\def\@onedot{\ifx\@let@token.\else.\null\fi\xspace}

 \def\vs{\emph{vs}\onedot}
 
\makeatother

\newcommand{\colfigwidth}{0.62\linewidth}

\usepackage{multirow}
\usepackage{enumitem}
\usepackage{makecell}
\usepackage{pifont}
\usepackage{capt-of}  
\definecolor{pendorange}{HTML}{ED8D5A}

\newcommand{\cmark}{\ding{51}}
\newcommand{\xmark}{\ding{55}}
\newcommand{\Fone}{F1\xspace}     
\newcommand{\Ftwo}{F2\xspace}     
\newcommand{\Fthree}{F3\xspace}   
\newcommand{\direct}{\textsc{solve}\xspace}      
\newcommand{\render}{\textsc{draw}\xspace}       
\newcommand{\think}{\textsc{think}\xspace}       
\newcommand{\ours}{PixelProbe\xspace}           
\newcommand{\flux}{FLUX.1 Kontext\xspace}
\newcommand{\qwen}{Qwen-Image-Edit\xspace}
\newcommand{\bagel}{BAGEL\xspace}
\newcommand{\hunyuan}{HunyuanImage~3.0\xspace}
\newcommand{\wan}{Wan~2.2\xspace}
\newcommand{\vbvr}{VBVR-Wan2.2\xspace}

\newif\ifarxiv
\providecommand{\colfigwidth}{\linewidth}

\arxivtrue

\makeatletter
\AtBeginDocument{%
  \let\cof@label\label
  \renewcommand{\label}[1]{\cof@label{#1}\cof@label{main-#1}}%
}
\makeatother

\makeatletter
\providecommand\@LN[2]{}
\providecommand\@LN@column[1]{}
\makeatother

\newcommand{\afflogo}[3][1.5em]{\raisebox{#3}{\includegraphics[height=#1]{#2}}}  
\renewcommand\Authfont{\centering\normalfont\bfseries\fontsize{11}{15}\selectfont}
\renewcommand\Affilfont{\centering\normalfont\fontsize{10}{15}\selectfont}

\title{\centering Do Generators Think in Pixels? \\ Locating Reasoning in Image \\ and Video Generators}
\runningtitle{Do Generators Think in Pixels? Locating Reasoning in Image and Video Generators}

\author{%
    {\Authfont
    \textbf{Qianqi Yan}\textsuperscript{1} \quad
    \textbf{Jinru Han}\textsuperscript{2} \quad
    \textbf{Kaizhi Zheng}\textsuperscript{3} \quad
    \textbf{Yuhang Gan}\textsuperscript{3} \quad
    \textbf{Xin Eric Wang}\textsuperscript{1}
    }\\
    {\Affilfont
    \textsuperscript{1} \afflogo{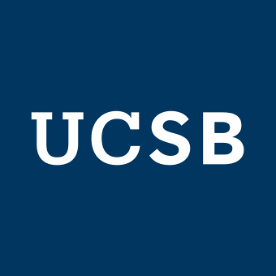}{-0.7ex} University of California, Santa Barbara \quad
    \textsuperscript{2} \afflogo[1em]{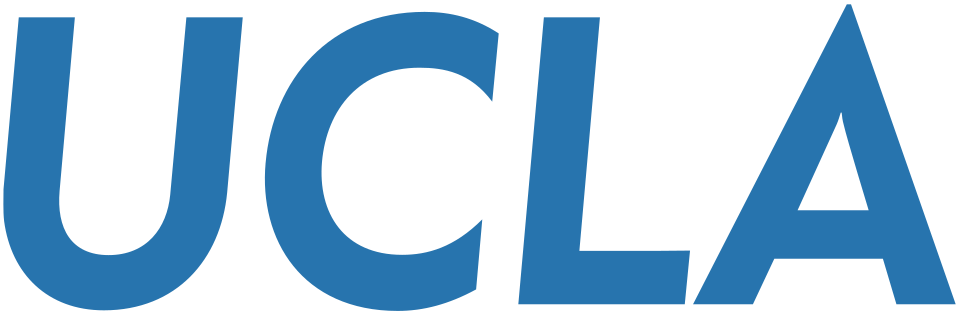}{-0.2ex} University of California, Los Angeles \\
    \textsuperscript{3} \afflogo[1.1em]{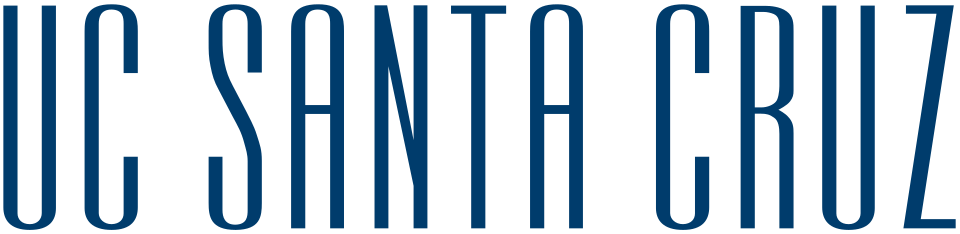}{-0.3ex} University of California, Santa Cruz
    }
}

\begin{document}

\begin{abstract}
Image and video generators are increasingly tested as visual reasoners: given a problem as an image, they must generate the answer. When they succeed, it is unclear whether the reasoning happened in pixels or in words, and when they fail, whether they lacked the answer or the ability to draw it. 
We separate these cases with \ours, a diagnostic suite curated from existing benchmarks: 1,800 problems from ten benchmarks, from text-only math to visual math to mazes, ARC and Queens, posed in paired views: solve and draw the answer, draw an answer we give, and answer in the model's own words.
We test generators grouped by where reasoning can happen: in the denoiser, in a vision-language encoder, or in written text. 
Only one model solves text and visual math, and it does so by reasoning in text and rewriting the task into an instruction that states the answer; all others, including a unified model with its thinking mode on, solve almost nothing. Yet the same models draw a given answer most of the time, and one model's thinking trace states
the correct answer for 28\% of numeric problems while its image shows none of them; the successful model draws the value its rewritten instruction states in 98\% of filled answer boxes. 
Apparent solving in pixels is mostly a shortcut: models solve the mazes whose path follows the outer corridor and few others, and given the full solution they still cannot draw ARC grids or Queens boards.
Today's generators reason in words, not pixels, and fail most at carrying the answer from words to the image.
\end{abstract}

\newcommand{\projecturl}{\url{https://jackie-2000.github.io/pixelprobe.github.io/}}
\newcommand{\dataurl}{\url{https://huggingface.co/datasets/rippleripple/PixelProbe}}
\newcommand{\codeurl}{\url{https://github.com/UCSB-AI/PixelProbe}}
\makeatletter
\g@addto@macro\theabstract{\par\vspace{10pt}\noindent
  {\faGlobe~\bfseries Project Page:} \projecturl\\[2pt]
  {\faDatabase~\bfseries Data:} \dataurl\\[2pt]
  {\faGithub~\bfseries Code:} \codeurl\par\vspace{6pt}}
\makeatother
\maketitle

\begin{figure}[!ht]
\centering
\input{sec/0_teaser}
\end{figure}

\section{Introduction}
\label{sec:intro}

\begin{figure*}[t]
\centering
\includegraphics[width=\linewidth]{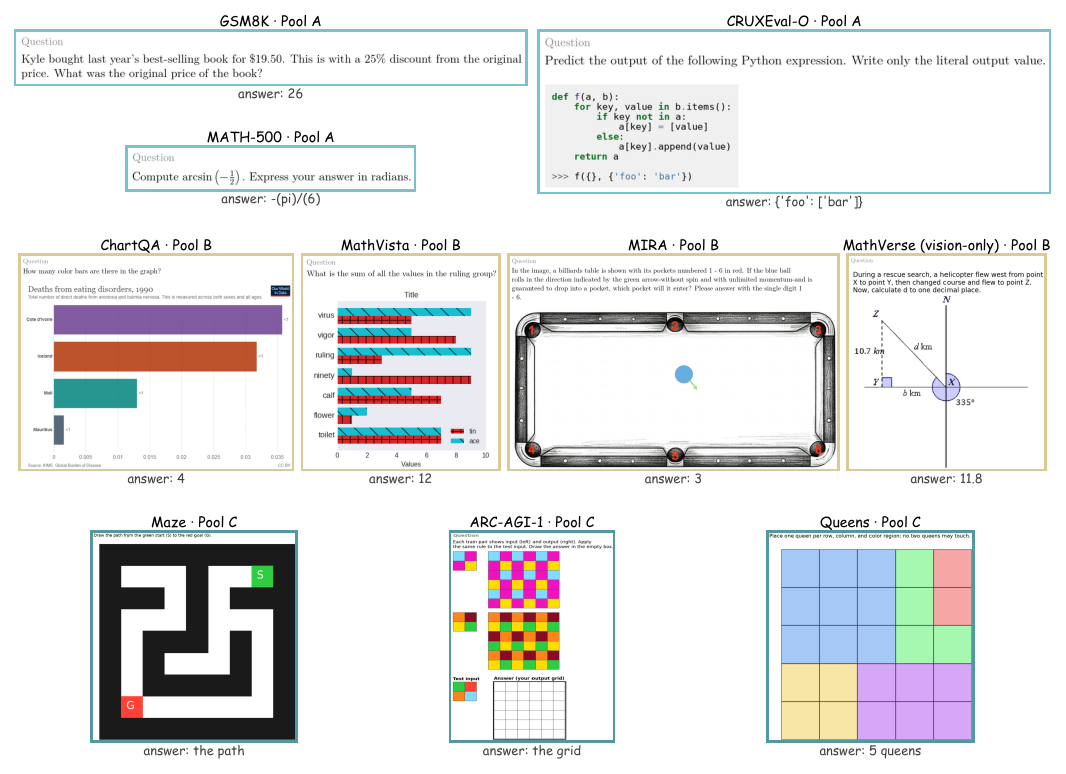}
\caption{\textbf{One input per source.} Every problem is rendered on a 1024$\times$1024 canvas. Pools A and B end
in an empty box labeled ``Answer'' below the question (cropped here for legibility; full canvases in
\cref{fig:teaser}\,\ding{173}); Pool C contains the puzzle with an empty target (the maze, the empty output grid,
the empty board). MathVerse is shown in its vision-only version; each MathVerse problem appears in five versions.}
\label{fig:examples}
\end{figure*}

Image and video generators are now tested as reasoners. A video model asked to animate a maze draws a path
through it~\cite{wiedemer2025video}; image editors fill in worksheets~\cite{wisp}, complete ARC grids and place
queens on a board~\cite{amaze}; unified models write a reasoning trace before they draw~\cite{bagel,hunyuanimage3}.
More than a dozen benchmarks now score generators on problems whose answer must appear in the output
pixels~\cite{guo2025mmecof,videothinkbench,vrbench,tivibench,vreasonbench,mmgr,vbvr,vgibench,vbvrpro,solveedit,rigbench},
and the term ``chain-of-frames'' suggests that a generator can reason the way a language model does with a chain of
thought~\cite{cot}, but in pixels.

These benchmarks ask \emph{whether} the answer appears, not \emph{where} it came from, and a single accuracy number
hides three different stories. A correct drawing may come from reasoning in text: an LLM prompt rewriter in front of
a video model can solve the problem before any pixel is generated~\cite{wiedemer2025video}, and a planning stage
in front of an editor raises its score~\cite{solveedit}. A wrong drawing may come from a model that knew the answer
but could not draw it, or from one that could draw anything it was told but did not know what to draw. Until these
are separated, a benchmark score says little about whether generators reason in pixels at all.

We separate them with \ours, a diagnostic suite that adds controls to existing data rather than new tasks. We take 1,800 problems from ten benchmarks, from text-only math (GSM8K, MATH-500, CRUXEval)
through visual math (MathVerse, MathVista, ChartQA, MIRA) to visual puzzles (mazes, ARC, Queens), render each one as
an image with an empty answer region, and pose it in paired views that change one thing at a time
(\cref{fig:teaser}\,\ding{173}): solve it and draw the answer (\direct); draw an answer we give (\render); and, for
models that write text, the answer in their own words (\think). We test generators grouped by \emph{where} reasoning
can happen: only in the denoiser (\Fone: \flux, \wan, \vbvr), also in a vision-language encoder's hidden states
(\Ftwo: \qwen), or also in written text (\Fthree: \bagel with thinking off and on, \hunyuan). We ask three questions:
\begin{itemize}[leftmargin=*,itemsep=1pt,topsep=2pt]
\item \textbf{RQ1:} Can generators solve problems when the answer must be drawn, and does it depend on where they
can reason and on how much of the problem is in text?
\item \textbf{RQ2:} When they fail, do they lack the answer, or the ability to draw it?
\item \textbf{RQ3:} When they succeed, where does the reasoning happen: in pixels, or in words?
\end{itemize}

Our findings:
\begin{itemize}[leftmargin=*,itemsep=2pt,topsep=2pt]
\item \textbf{Only a generator that reasons in words solves text and visual math} (\cref{sec:rq1}). \hunyuan solves
18.5\% of text-native and 13.1\% of visual math problems; every other model solves almost none, including \bagel with
its thinking mode on. \hunyuan's accuracy falls with problem difficulty, like a text reasoner's, and does not fall as
MathVerse moves the problem from text into the diagram.
\item \textbf{For written answers, generators fail to know, not to draw; for grid answers, they fail to draw}
(\cref{sec:rq2}). Given the answer, models write it in 32--96\% of cases (\qwen: about 90\%), yet produce none
themselves; drawing fails mainly on long answers. Given the full solution of an ARC grid or a Queens board, they
draw under 3\%, so failures on grid tasks say little about reasoning. \bagel's trace states the correct
answer for 28\% of problems with a numeric answer, and its image shows none of them.
\item \textbf{Apparent reasoning in pixels is mostly a shortcut; real successes go through text} (\cref{sec:rq1,sec:rq3}).
Without a written trace, \flux, \qwen and \wan solve 54--80\% of mazes whose path follows the outer corridor and
0--13\% of the rest; neither video model solves any of the 34 harder mazes in its subset. The one model that solves
harder mazes writes the route down first. \hunyuan succeeds by rewriting the task into a drawing instruction that
states the answer, turning solving into drawing; where it fills the box, it draws the value its rewrite states in
98\% of cases.
\end{itemize}
We find little evidence that today's open generators reason in pixels. Where they reason, they reason in words, and
the step that fails most is carrying the answer from the words into the image.

\section{Related work}
\label{sec:related}

\textbf{Video generators as reasoners.}
Veo~3 solves mazes, symmetry and physics puzzles zero-shot~\cite{wiedemer2025video}, which started a line of
benchmarks for reasoning in video generation~\cite{guo2025mmecof,videothinkbench,vrbench,tivibench,genvire,
vreasonbench,mmgr,vgibench,vwgbench}. VBVR~\cite{vbvr} and VBVR-Pro~\cite{vbvrpro} scale this to hundreds of
procedural tasks with rule-based scorers, compare image, video and interleaved generators, and train them with
reinforcement learning, as do~\cite{videorlvr,wanr1}. These works measure \emph{whether} a generator reaches the
answer and how to improve it; we measure \emph{where} the answer comes from, with two controls that, to our
knowledge, these benchmarks do not report: a drawing-only view with the answer given, and the model's own text.

\textbf{Image editing and generation as reasoning.}
Reasoning-informed editing and generation are tested on knowledge, causal and spatial edits~\cite{wise,risebench,
krisbench,t2ireasonbench,rigbench}, on drawing during reasoning~\cite{rbenchv,mathcanvas,mira}, on mazes and
Queens~\cite{amaze} and on goal-driven problem solving~\cite{solveedit}. Closest to our format, WISP~\cite{wisp}
asks editors to solve worksheets in place and varies how the instruction is given, MathGen~\cite{mathgen} asks for
a rendered math answer, and VideoThinkBench~\cite{videothinkbench} poses GSM8K and MATH to a video model. None of
them gives the model the answer to separate rendering from reasoning, groups models by where reasoning can happen,
or moves the same problem from text into the image, as we do with MathVerse~\cite{mathverse}.

\textbf{Thinking before generating.}
Unified models can write text before they draw~\cite{bagel,hunyuanimage3}, and many methods add a reasoning or
planning stage in front of a generator~\cite{reasonedit,thinkgen,unireason,unifiedthinker,thinkthengen,
mmadaparallel}; a planner stage or a prompt rewriter raises scores~\cite{solveedit,vwgbench}. Several works report
a gap between what a model understands and what it draws~\cite{t2ireasonbench,rigbench,realunify,unimmmu}, and
find that thinking can hurt~\cite{mmadaparallel} or that the generator relies more on visual state than on
reasoning tokens~\cite{v2v}. We measure this gap item by item on problems with verifiable answers, and show where
it comes from: an answer in the trace that never reaches the drawing step.

For video diffusion models, reasoning has been located in the denoising steps rather than across
frames~\cite{demystifying}. For language models, chains of thought are not always faithful to the computation that
produces the answer~\cite{turpin,lanham}. We ask the corresponding question for image generators that can and
cannot write text, and find that their successes go through the text.

\section{RQ1: Can Generators Solve Problems by Drawing the Answer?}
\label{sec:rq1}

\subsection{\ours}
\label{sec:pools}

\ours curates problems from established benchmarks, so that the problems, their answers
and their difficulty are already known, and re-render them so that the answer must be drawn
(\cref{fig:examples,tab:data}). The three pools move the problem from text into the image.

\textbf{Pool A, text-native.} The question is pure text: GSM8K~\cite{gsm8k}, MATH-500~\cite{math,lightman} and
CRUXEval output prediction~\cite{cruxeval}, in three difficulty bins of 200 (MATH level, GSM8K solution steps, code
length). \textbf{Pool B, visual math.} A figure or chart carries part of the problem. MathVerse~\cite{mathverse}
gives every problem in five versions that move information from the text into the diagram (Text-Dominant, Text-Lite,
Vision-Intensive, Vision-Dominant, Vision-Only); we keep all five for 300 free-form problems. MathVista~\cite{mathvista},
ChartQA~\cite{chartqa} and MIRA~\cite{mira} add 100 numeric problems each. \textbf{Pool C, visual-native.} The answer is
naturally spatial: ARC-AGI-1 evaluation tasks~\cite{arc}, mazes and Queens puzzles~\cite{amaze}. For ARC we use the
first test input and draw the empty output grid at the correct size, so the task tests the rule, not the size. We
generate mazes (7$\times$7, 9$\times$9 and 13$\times$13 squares, one size per bin) and Queens boards (sizes 5--8)
with a fixed seed, and keep only boards with exactly one solution, checked by brute force.

Every problem is drawn on a 1024$\times$1024 canvas. The answer box has a fixed height per source, so its size does
not reveal the length of the answer.

\begin{table}[t]
\centering\small
\setlength{\tabcolsep}{3pt}
\begin{tabular}{@{}llrll@{}}
\toprule
Pool & Source & Items & Answer & Read by \\
\midrule
\multirow{3}{*}{\makecell[l]{A\\text-native}} & GSM8K~\cite{gsm8k} & 150 & number & \multirow{3}{*}{\makecell[l]{box\\reader}} \\
 & MATH-500~\cite{math,lightman} & 350 & expression & \\
 & CRUXEval-O~\cite{cruxeval} & 100 & Python literal & \\
\midrule
\multirow{4}{*}{\makecell[l]{B\\visual\\math}} & MathVerse~\cite{mathverse} & 300$\times$5 & number & \multirow{4}{*}{\makecell[l]{box\\reader}} \\
 & MathVista~\cite{mathvista} & 100 & number & \\
 & ChartQA~\cite{chartqa} & 100 & number & \\
 & MIRA~\cite{mira} & 100 & number/label & \\
\midrule
\multirow{3}{*}{\makecell[l]{C\\visual-\\native}} & Mazes & 265 & path & \multirow{3}{*}{pixels} \\
 & ARC-AGI-1~\cite{arc} & 185 & grid & \\
 & Queens~\cite{amaze} & 150 & placement & \\
\midrule
\multicolumn{2}{@{}l}{Total} & \multicolumn{3}{l}{1,800 problems, 3,000 images} \\
\bottomrule
\end{tabular}
\caption{\textbf{Problems in \ours.} Ten sources in three pools of 600 problems. MathVerse contributes each problem in five
versions, from text-dominant to vision-only. Pools A and C have three difficulty bins of 200.}
\label{tab:data}
\end{table}

\subsection{Models and setup}
\label{sec:models}

We group generators by where a multi-step computation can happen (\cref{fig:teaser}\,\ding{173}).
\textbf{\Fone, text encoder $\rightarrow$ diffusion:} a frozen text encoder reads the prompt, so any reasoning must
happen in the denoiser over visual latents. \flux~[dev]~\cite{kontext} (T5 and CLIP encoders) is the strongest open
editor of this design; newer open editors all read the prompt with an LLM or VLM. Its video counterparts are \wan
I2V-A14B~\cite{wan} and \vbvr, the same architecture fine-tuned for visual reasoning~\cite{vbvr}.
\textbf{\Ftwo, VLM-conditioned diffusion:} a vision-language model reads image and instruction in one forward pass and
its hidden states condition the denoiser; reasoning can happen in those states but is never written out. We use
\qwen-2511~\cite{qwenimage} (Qwen2.5-VL-7B reader).
\textbf{\Fthree, unified models that can think in text:} one transformer reads and writes text and image tokens, so
the model can write a reasoning trace before it draws. We use \bagel-7B-MoT~\cite{bagel} with thinking off and on
(same weights; only the written trace changes) and \hunyuan Instruct~\cite{hunyuanimage3}, an 80B mixture-of-experts
model that thinks before it edits.

All models run zero-shot with official weights and model-card settings, one seed per item, prompt enhancers off. The
\direct prompt asks the model to solve the problem, draw only the answer, and change nothing else (prompts in the
\ifarxiv appendix, \cref{sup:prompts}\fi). Video models run on a 300-item subset (100 per pool) and are read from their last frame.

\textbf{Evaluation setup.} Pools A and B are read by a multimodal reader (Claude Opus~5.5) that transcribes the
content of the answer box from the output image, or writes \texttt{EMPTY}. The transcription is compared with the
reference by rules (numbers to the reference's precision, Python literals, symbolic equivalence); only if the rules
cannot decide does a yes/no judge compare the two, tolerating small drawing glitches in a correct answer
(``sqr'(147)'' for $\sqrt{147}$) but not in CRUXEval literals. Pool C is read from pixels with no model in the loop:
a maze is solved if the blue line covers exactly the solution path and crosses no wall, ARC if every output cell has
the right colour, Queens if dark marks sit on exactly the solution squares. 

\subsection{Results}
\label{sec:rq1res}

\begin{table*}[t]
\centering\small
\setlength{\tabcolsep}{3.2pt}
\resizebox{\linewidth}{!}{%
\begin{tabular}{@{}ll ccc cccc cccc ccc@{}}
\toprule
 & & \multicolumn{3}{c}{Pool A: text-native} & \multicolumn{4}{c}{Pool B: visual math} & \multicolumn{4}{c}{Pool C: visual-native} & \multicolumn{3}{c}{Pool avg.} \\
\cmidrule(lr){3-5}\cmidrule(lr){6-9}\cmidrule(lr){10-13}\cmidrule(l){14-16}
Model & Fam. & GSM8K & MATH-500 & CRUXEval & ChartQA & MathVista & MIRA & MathVerse & Maze 0--1t & Maze 2+t & ARC & Queens & A & B & C \\
\midrule
FLUX.1 Kontext [dev] & \Fone & 0.0 & 0.0 & 0.0 & 0.0 & 0.0 & 0.0 & 0.0 & 54.0 & 12.9 & 0.0 & 0.0 & 0.0 & 0.0 & 11.7 \\
\addlinespace[2pt]
Qwen-Image-Edit-2511 & \Ftwo & 0.0 & 0.0 & 0.0 & 0.0$^{*}$ & 0.0 & 2.0 & 0.0$^{*}$ & \textbf{65.5} & 8.4 & 0.0 & 0.0 & 0.0 & 0.1$^{*}$ & 12.0 \\
\addlinespace[2pt]
BAGEL-7B-MoT, think off & \Fthree & 0.0 & 0.0 & 0.0 & 0.0 & 0.0 & 0.0 & 0.0 & 0.0 & 0.0 & \textbf{0.5} & 0.0 & 0.0 & 0.0 & 0.2 \\
BAGEL-7B-MoT, think on & \Fthree & 0.0 & 0.0 & 0.0 & 0.0 & 0.0 & 0.0 & 0.0 & 1.1 & 0.0 & \textbf{0.5} & 0.0 & 0.0 & 0.0 & 0.3 \\
HunyuanImage 3.0, think on & \Fthree & \textbf{20.0} & \textbf{21.4} & \textbf{6.0} & \textbf{16.0} & \textbf{20.0} & \textbf{4.0} & \textbf{13.0} & 23.0 & \textbf{37.1} & 0.0 & 0.0 & \textbf{18.5} & \textbf{13.1} & \textbf{14.3} \\
\midrule
\multicolumn{16}{@{}l}{\textit{Video, last frame}} \\
Wan 2.2 I2V-A14B & \Fone & 0.0 & 0.0 & 0.0 & 0.0 & 0.0 & 0.0 & 0.0 & 80.0 & 0.0 & 0.0 & 0.0 & 0.0 & 0.0 & 8.0 \\
VBVR-Wan2.2 & \Fone & 0.0 & 0.0 & 0.0 & 0.0 & 0.0 & 0.0 & 0.0 & 0.0 & 0.0 & 3.2 & 0.0 & 0.0 & 0.0 & 1.0 \\
\bottomrule
\end{tabular}}
\caption{\textbf{Solve and draw (direct view), accuracy in \%.} Each model gets the problem as an image and must draw the answer; one seed. Pool A/B answers are read from the answer box, Pool C answers from pixels. Mazes are split by the number of turns in the solution path: 0--1-turn paths run along the outer corridor and can be drawn without solving. Pool averages are over items (Pool B counts each of the 5 MathVerse versions). Best image model per column in bold. $^{*}$\,not all items scored yet.}
\label{tab:main}
\end{table*}

\textbf{Only the model that reasons in words solves text and visual math.}
\hunyuan answers 18.5\% of Pool A and 13.1\% of Pool B (\cref{tab:main}). Every other model answers almost none:
\flux, \qwen and \bagel are at 0\% on all seven sources (\qwen solves 2 of 1,795 Pool B items). \bagel with its
thinking mode on is no better than with it off (0 of 2,400 items in both settings): writing a trace is not
enough by itself (\cref{sec:rq3}). Neither video model solves a Pool A or B item of its subset.

\begin{figure*}[t]
\centering
\includegraphics[width=\linewidth]{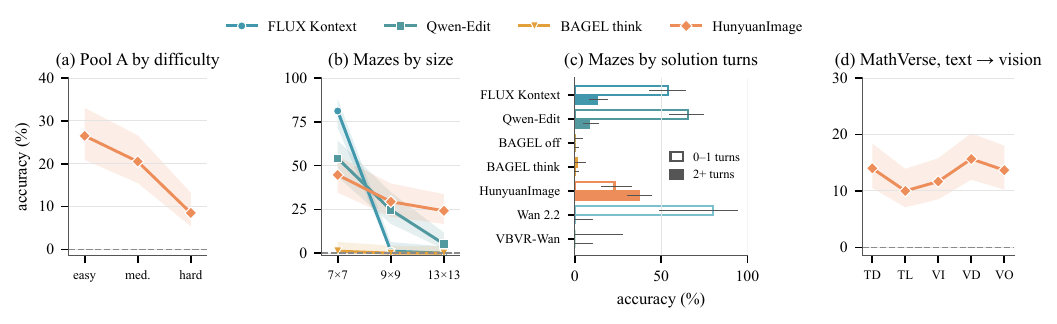}
\caption{\textbf{Solving by drawing} (\direct, 95\% Wilson intervals). \textbf{(a)}~Pool A by difficulty bin and
\textbf{(b)}~mazes by size: models not drawn as a line are at 0 throughout (dashed line). \textbf{(c)}~Mazes by turns
in the solution path; 0--1-turn paths follow the outer corridor. Video models: 44-maze subset. \textbf{(d)}~MathVerse
from text-dominant (TD) to vision-only (VO). Without a written trace, maze solving collapses beyond the smallest
mazes and the edge-following paths; \hunyuan degrades gracefully and does not suffer as the problem moves into the
diagram.}
\label{fig:rq1}
\end{figure*}

\textbf{The successful model behaves like a text reasoner.}
\hunyuan's accuracy falls with difficulty, from 26.5\% on the easiest third of Pool A to 8.5\% on the hardest
(\cref{fig:rq1}a), following the difficulty levels the source benchmarks assign to the text of the problems.

\textbf{Apparent maze solving is a shortcut.}
Mazes are the one task on which models without a written trace seem to succeed: \flux solves 26.4\% and \qwen 27.2\%.
Two splits remove most of this. By size, \flux solves 81.2\% of 7$\times$7 mazes, 1.2\% of 9$\times$9 and none of
13$\times$13; \qwen falls from 54.1\% to 5.3\% (\cref{fig:rq1}b). By turns, on the 87 mazes whose path has at most one
turn and so follows the outer corridor, \flux (54.0\%), \qwen (65.5\%) and \wan (8 of 10) draw it; on the 178 mazes
that need two or more turns they fall to 12.9\%, 8.4\% and 0 of 34 (\cref{fig:rq1}c). \Cref{fig:teaser}\,\ding{172}
shows the strategy: \qwen draws the outer loop of the maze through its walls. \hunyuan is the only model that does
better on the harder mazes (37.1\% \vs 23.0\%) and keeps 24.2\% on 13$\times$13 mazes. \vbvr, fine-tuned on the VBVR
reasoning suite~\cite{vbvr}, solves none of its 44 mazes and one ARC task. No model solves a Queens board, and ARC is
solved once in 185 tasks by each \bagel setting and by no other image model.

\textbf{Moving the problem from text into the figure costs nothing.}
If generators reasoned better over pixels than over text, they should do relatively better as a problem moves from
text into the diagram. MathVerse holds the problem fixed and moves it. \hunyuan's accuracy stays between 10.0\% and
15.7\% across the five versions, with overlapping intervals (\cref{fig:rq1}d), and every other image model stays at 0.
The model that can solve these problems reads the diagram about as well as the text; the others solve neither.

\section{RQ2: Do Generators Fail to Know or Fail to Draw?}
\label{sec:rq2}

A generator that fails in \direct may not know the answer, or may know it and fail to draw it. We separate the two
with two controls on the same items: the \render view gives the model the answer, and the \think view reads the
answer from the model's own text.

\subsection{Can generators draw the answer when told?}
\label{sec:render}

\textbf{Setup.} In \render, the prompt states the answer and asks only that it be drawn: ``Write exactly `12' inside
the box'' for Pools A and B; for Pool C, the list of maze moves, the output grid's colours row by row, or the column
of each queen. Everything else is as in \direct. For MathVerse we use the Vision-Dominant version only, and compare
with \direct on the same items. \render was run for \flux and \qwen on all 1,800 items, for \bagel with thinking off
on Pools A and B, ARC and part of the mazes, and for \hunyuan on Pool A, ChartQA and part of MathVerse; it was not run for \bagel with
thinking on, whose weights are those of \bagel with thinking off.

\begin{figure*}[h]
\centering
\includegraphics[width=\linewidth]{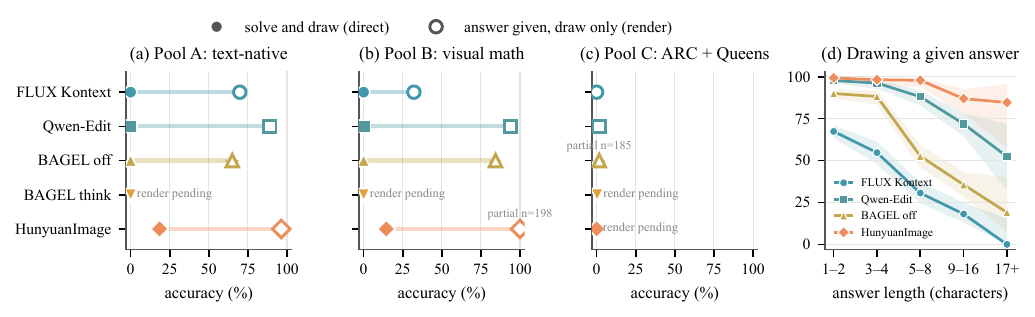}
\caption{\textbf{Solving \vs drawing.} \textbf{(a--c)}~Filled: accuracy when the model must solve the problem and draw
the answer (\direct). Hollow: accuracy when the answer is given and the model only has to draw it (\render), on the same
items. For written answers (Pools A, B) the gap spans most of the scale; for grid answers (ARC, Queens) both are near
zero. Mazes are left out of (c): their \render prompt is not a drawing control (\cref{sec:render}). \textbf{(d)}~\render accuracy on Pools A and B by answer length: drawing a given answer fails mainly on long
answers (dashed: partial coverage). 95\% Wilson intervals.}
\label{fig:knowdraw}
\end{figure*}

\textbf{For written answers, drawing is not the bottleneck.}
Given the answer, \qwen writes it correctly in 89.0\% of Pool A and 94.0\% of Pool B items, yet solves 0\% and
0.3\% of the same items (\cref{fig:knowdraw}a,b). \flux writes a given answer in 69.8\% and 32.2\% of cases and solves
none. \bagel without thinking writes 65.0\% and 84.3\% and solves none. \hunyuan writes 96.3\% of given Pool A answers
but solves 18.5\%; even the one model that solves problems fails mostly for lack of the answer. For every model and
pool, the gap between \render and \direct is 32 to 94 points: the failures in \direct are failures to produce the
answer, not to write it.

\textbf{Drawing fails on long answers.}
What limits drawing is the length of the answer (\cref{fig:knowdraw}d). \qwen writes 98\% of answers of one or two
characters and 52\% of those longer than 16; \flux falls from 67\% to none, and \bagel from 90\% to 19\%. \hunyuan
writes 98\% or more up to 8 characters and 87\% at 9--16. CRUXEval literals are the hardest answers to draw for every
model (18--82\%). Long answers are thus the only place where \render is a real ceiling for \direct in Pools A and B.

\textbf{For grid answers, drawing is the bottleneck.}
ARC and Queens reverse the picture (\cref{fig:knowdraw}c). Given the full output grid, colour by colour, \qwen draws
2.7\% of ARC grids, \bagel 1.6\% and \flux none; given the column of each queen, neither \qwen nor
\flux draws a correct Queens board. The outputs have the right format with wrong cells: partial credit rises when the answer is given (\qwen gets
27\% of ARC cells right when solving and 39\% when told the colours; \bagel 2\% and 40\%) but stays far from complete.
A model that reasoned perfectly would still fail almost all of these tasks, so ARC and Queens failures by themselves
say nothing about whether a generator reasons.

\textbf{The maze control measures reading, not drawing.}
For mazes, \render states the route as a string of moves (``UULLDD\ldots''). Models write the string into the maze
instead of following it: in 17 of 26 inspected \qwen outputs the letters appear in the image, against 1 of 26 in
\direct, and \flux writes ``DDDD\ldots RRRR'' in blue. \render maze accuracy (\flux 2.3\%, \qwen 7.9\%) therefore falls
below \direct (26.4\%, 27.2\%) and is not a drawing ceiling; we leave mazes out of \cref{fig:knowdraw}c. Whether mazes
are limited by drawing is answered instead by the turn split of \cref{sec:rq1res}.

\subsection{What fills the box instead?}
\label{sec:outcomes}

\begin{figure}[t]
\centering
\includegraphics[width=\colfigwidth]{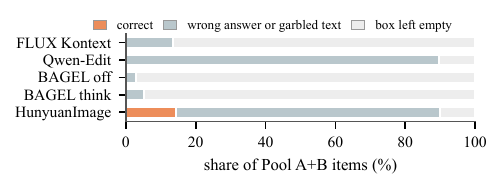}
\caption{\textbf{What models put in the answer box} (Pools A and B, \direct, as transcribed by the reader). Models
without a written trace mostly leave the box empty (\flux, \bagel) or fill it with copied or garbled text (\qwen).}
\label{fig:outcomes}
\end{figure}

When they fail, models without a written trace do not guess (\cref{fig:outcomes}). \flux leaves the box empty in
86.6\% of Pool A and B items, \bagel in 97.0\% (thinking off) and 94.8\% (thinking on). \qwen writes something in
89.5\% of items; in the outputs we inspected, this is text copied from the instruction or question, or garbled glyphs
(\cref{fig:teaser}\,\ding{172}). Only 9.5\% of \qwen's boxes hold a short string of at most 20
characters, the length of a typical answer. \hunyuan leaves 10.0\% of boxes empty, answers 14.4\% correctly, and in
59.1\% of items writes a short string that is a wrong answer, mostly a number or expression. The models that cannot
solve a problem thus mostly do not attempt an answer: they leave the box as it is, or fill it with text that is not
an answer. The one model that reasons in text attempts an answer almost every time.

\subsection{Do generators know the answer they fail to draw?}
\label{sec:think}

\begin{figure}[t]
\centering
\includegraphics[width=\colfigwidth]{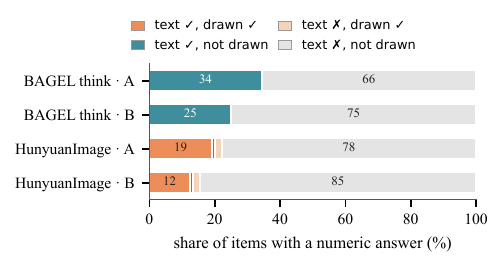}
\caption{\textbf{Does the answer in the model's own text reach the image?} Pool A and B items with a numeric answer
(\direct). ``Text'': the final answer of \bagel's thinking trace, or the value \hunyuan's rewritten instruction
states. \bagel states the correct answer for 25--34\% of items and draws none of them; \hunyuan draws almost
exactly the items whose rewrite states the correct answer.}
\label{fig:2x2}
\end{figure}

\textbf{Setup.} For the two models that write text before drawing, we take the answer stated in the text they
produced in \direct: for \bagel, the final answer of its thinking trace (``the answer is $x$'', or the last
``$=x$''); for \hunyuan, the value its rewritten instruction tells the generator to write (``write the number
`12'\,''). We extract both with fixed rules and score them with the same rule matcher as the drawings, on the
1,731 Pool A and B items whose reference is a single number, where the rules decide every comparison without a
judge. In a hand check of 18 random extractions, every extracted value was the answer the text states. Each item
then falls in one cell of a 2$\times$2 table: the stated answer is right or wrong, and the drawing is right or wrong
(\cref{fig:2x2}).

\textbf{\bagel knows the answer but does not draw it.}
\bagel's trace often reaches the right answer. On the MathVista question in \cref{fig:teaser}, it writes ``add these
values: 3 + 9 = 12'', then leaves the box empty. Across the 1,731 items, its trace ends in the correct answer for
27.5\% (34.3\% of Pool A, 25.0\% of Pool B), and not one of these answers is drawn (\cref{fig:2x2}): its box is empty
for 94.8\% of all Pool A and B items. The answer exists in the model's own text, and the same weights draw a given answer in 65.0\%
of Pool A and 84.3\% of Pool B items (\cref{sec:render}), but the first does not reach the second. The failure is in
the bridge from text to pixels, not in the reasoning or the rendering.

\textbf{\hunyuan draws what its rewrite states.}
\hunyuan's rewrite states the correct answer for 15.1\% of the items, and the image shows it for 245 of these 261
(94\%), close to its \render accuracy. Items drawn correctly without a correct stated answer are rare (2.1\%). For
this model, whether the drawing is right is decided almost entirely by whether the text is right
(\cref{sec:rewrite}).

\section{RQ3: When Generators Succeed, Where Does the Reasoning Happen?}
\label{sec:rq3}

\hunyuan is the only model that solves problems beyond the edge-following mazes. We now look at how it does so, and
at what the other models do with their own reasoning.

\subsection{The successful model turns solving into drawing}
\label{sec:rewrite}

\begin{figure}[t]
\centering
\includegraphics[width=\colfigwidth]{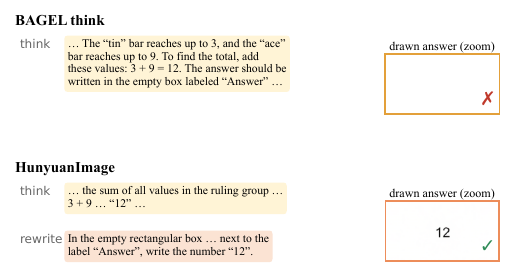}
\caption{\textbf{Two thinking models on the same item.} Both compute $3+9=12$ in text. \bagel's trace ends without a
drawing instruction and its box stays empty; \hunyuan's ends in a rewritten instruction that states the answer, which it
then draws. Text is quoted from the models' outputs (abridged at ``\ldots'').}
\label{fig:trace}
\end{figure}

\hunyuan's output text has two parts: a reasoning trace, then a rewritten instruction for its own image generator
(\cref{fig:trace}). For the chart question, the trace reads off the two bars and adds them; the rewrite says
``write the number `12'\,''. For a maze, the rewrite is a numbered list of line segments, square by square. The model
turns the \direct task into a \render task, the view in which it draws 96.3\% of Pool A answers. On the 1,731
Pool A and B items with a numeric answer, the rewrite states a value to write in 88.2\% of cases, and wherever the
box is filled, the drawn answer matches the stated value in 98.2\% (1,335 of 1,360). If this is how the model
succeeds, its \direct accuracy should be close to the accuracy of its stated answers times its \render accuracy. It
is: on Pool A, the rewrite is correct for 20.0\% of these items, which with 96.3\% \render accuracy predicts 19.3\%,
against 21.3\% observed; on Pool B, 13.3\% stated against 14.5\% observed. Almost all of \hunyuan's solving
happens before the image is generated, in text.

\textbf{Thinking helps only when the answer reaches the drawing instruction.}
\bagel also thinks, and its trace is often right (\cref{sec:think}), but the trace ends without an instruction that
states what to draw, and the box stays empty. With thinking on, \bagel solves no more than with thinking off. The
difference between the two \Fthree models is not whether they reason in text (both do) but whether the text is handed
to the generator in a form it can draw. On mazes the effect is visible in the numbers: the only model that improves on
mazes with more turns is the one that writes the route down (\cref{fig:rq1}c). \hunyuan is also the largest model we
test, so its success could partly reflect scale; running it without the trace and rewrite would separate the two,
and we leave this to future work.

\subsection{Does the drawing follow the text?}
\label{sec:faithful}

The rewrite need not be literally right for the drawing to be. In one 13$\times$13 maze, one step of \hunyuan's
rewrite moves right from the rightmost column of the maze, which is impossible, yet the drawn path is correct: the image
follows more than the literal text. For written answers, the agreement is close: the drawn value matches the
stated one in 98.2\% of filled boxes, and a correct statement is drawn correctly 94\% of the time
(\cref{sec:think}). Agreement does not prove that the drawing depends on the text; the image generator could reach
the same answer from the same hidden states. A causal test, which replaces the stated answer with a wrong one and
regenerates, is left to future work. For \bagel, the question does not arise: its trace states the answer, and the
image does not show it.

\subsection{Do video frames carry the reasoning?}
\label{sec:video}

Video generators are the natural candidates for reasoning in pixels: a clip could unfold the solution step by
step~\cite{wiedemer2025video}. On our subset they do not. \wan solves 8 of the 10 edge-following mazes and none of the
34 others; \vbvr solves no maze, and its one success, an ARC task, has an answer grid of a single colour. Neither
solves a Pool A or B problem. In the maze of \cref{fig:teaser}\,\ding{172}, \wan's last frame
redraws the maze itself, and \vbvr's draws a straight line from start to goal across the walls. We score the last
frame and do not analyse the frames before it; what the scores show is that, whatever the clip does on the way,
it does not end in a solution beyond the shortcut. Video diffusion
models denoise all frames jointly, and the computation they perform runs along the denoising steps rather than across
frames~\cite{demystifying}; the frames themselves need not carry a chain of reasoning.

\section{Discussion and Conclusion}
\label{sec:conclusion}

We asked where image and video generators reason when the answer must be drawn. Posing the same 1,800 problems in \ours for
solving, for drawing a given answer, and in the model's own words separates what a generator does not know from what
it cannot draw. Open generators solve text and visual math only when they reason in words and state the answer in the
instruction they draw from. Models that can draw an answer do not produce one, and a model whose trace finds the
answer does not draw it. Apparent solving in pixels is mostly a drawing shortcut, and grid answers are limited by
drawing itself.

\textbf{What generator reasoning benchmarks measure.}
For written answers, a generator's accuracy combines two skills we can now separate: producing the answer, which in
our study happens in text, and drawing it, which most models do well for short answers. For grid answers
(ARC, Queens), drawing is the binding skill. A benchmark that reports only \direct accuracy mixes the two, and on
grid tasks it mostly measures drawing. The drawing control must itself be drawable: a route given as letters is
written into the maze rather than followed. We suggest reporting a drawing-only control next to every reasoning score, splitting out instances
that a fixed drawing strategy solves (here, mazes along the outer corridor), and treating a video model's prompt
rewriter as part of the system under test.

\textbf{What would help generators reason.}
Our results point to the bridge rather than to either side. \bagel reasons in text and can draw, but the answer in its
trace does not reach the image; \hunyuan succeeds where its trace ends in an instruction that states the answer. This
favours designs that pass an explicit, drawable answer from the reasoning stage to the generator, and training signals
that reward agreement between the two~\cite{vbvrpro,videorlvr}. For grid answers, generators first need to follow a
precise drawing instruction, which none of the models we test can do.

\ifarxiv
\textbf{Limitations.}
Each item is run with one seed, so sources with 100 items have wide intervals, which we report. Closed generators are
not included: their prompt rewriting cannot be switched off, so they cannot tell where reasoning happens, but they would
show the ceiling. \hunyuan is both the only model that rewrites its instruction and the largest (80B mixture-of-experts);
the same model with thinking off would separate the two. Our evidence that its drawings follow its text is agreement,
not intervention: we do not edit the stated answer and regenerate. Video models run on a 300-item subset and are
scored on their last frame only. Pools A and B are read by an LLM reader; it passes the sanity checks of
\cref{sec:models} but has not been validated against human labels. The answers stated in the models' text are
extracted by rules and only for numeric references, which likely underestimates how often the text is right. The
drawing control for mazes states the route as letters, which models write rather than follow, so we have no drawing
ceiling for mazes. ARC output grids are drawn at the correct size, so ARC tests applying the rule, not inferring the
output size. Our mazes and Queens boards follow existing task definitions
but are generated by us.
\fi


\section*{LLM Usage Statement}
Claude Opus~5.5 (Anthropic) is part of the method: it transcribes the answer box of Pool A and B outputs and
judges answers the rules cannot decide (\cref{sec:models}). Claude was also used to analyze code; all numbers come from the scored result files, and the authors checked
every claim.

\bibliographystyle{ieeenat_fullname}   
\bibliography{main,related}

@article{wiedemer2025video,
  title={Video models are zero-shot learners and reasoners},
  author={Thadd{\"a}us Wiedemer and Yuxuan Li and Paul Vicol and Shixiang Shane Gu and Nick Matarese and Kevin Swersky and Been Kim and Priyank Jaini and Robert Geirhos},
  journal={ArXiv},
  year={2025},
  volume={abs/2509.20328},
  url={https://api.semanticscholar.org/CorpusID:281505752}
}

@article{guo2025mmecof,
  title={Are Video Models Ready as Zero-Shot Reasoners? An Empirical Study with the MME-CoF Benchmark},
  author={Ziyu Guo and Xinyan Chen and Ren-Rui Zhang and Ruichuan An and Yu Qi and Dong-Zhi Jiang and Xiang-Tai Li and Manyuan Zhang and Hong-Sheng Li and Pheng-Ann Heng},
  journal={2026 IEEE/CVF Conference on Computer Vision and Pattern Recognition- FINDINGS Track (CVPRF)},
  year={2025},
  pages={9176-9185},
  url={https://api.semanticscholar.org/CorpusID:282592160}
}

@article{videothinkbench,
  title={Thinking with Video: Video Generation as a Promising Multimodal Reasoning Paradigm},
  author={Jing-Qi Tong and Yu-Rong Mou and Hang-Cheng Li and Mingzhe Li and Yongzhuo Yang and Ming Zhang and Qi-Guang Chen and Tianyi Liang and Xiaomeng Hu and Y. Zheng and Xin-Chi Chen and Jun Zhao and Xuan-Jing Huang and Xi-Peng Qiu},
  journal={ArXiv},
  year={2025},
  volume={abs/2511.04570},
  url={https://api.semanticscholar.org/CorpusID:282812635}
}

@article{vrbench,
  title={Reasoning via Video: The First Evaluation of Video Models' Reasoning Abilities through Maze-Solving Tasks},
  author={Cheng Yang and Hai-Yuan Wan and Yi-Ran Peng and Xin Cheng and Zhao-Yang Yu and Jiayi Zhang and Jun-Chi Yu and Xin-Lei Yu and Xia-Wu Zheng and Dong-Zhan Zhou and Cheng-Lin Wu},
  journal={ArXiv},
  year={2025},
  volume={abs/2511.15065},
  url={https://api.semanticscholar.org/CorpusID:283103153}
}

@article{tivibench,
  title={TiViBench: Benchmarking Think-in-Video Reasoning for Video Generative Models},
  author={Harold Haodong Chen and Di-Sen Lan and Wenjie Shu and Qing-Yang Liu and Zi-Han Wang and Si-Rui Chen and Wen-Huang Cheng and Kang-Hao Chen and Hong-Fei Zhang and Zi-Xin Zhang and Rong-Jin Guo and Yu Cheng and Ying-Cong Chen},
  journal={ArXiv},
  year={2025},
  volume={abs/2511.13704},
  url={https://api.semanticscholar.org/CorpusID:283072293}
}

@article{genvire,
  title={Can World Simulators Reason? Gen-ViRe: A Generative Visual Reasoning Benchmark},
  author={Xin-Xin Liu and Zhao-Pan Xu and Ming Li and Kai Wang and Yong Jae Lee and Yu-Zhang Shang},
  journal={ArXiv},
  year={2025},
  volume={abs/2511.13853},
  url={https://api.semanticscholar.org/CorpusID:283080266}
}

@article{vreasonbench,
  title={V-ReasonBench: Toward Unified Reasoning Benchmark Suite for Video Generation Models},
  author={Yang Luo and Xuan-Lei Zhao and Baijiong Lin and Ling-Ting Zhu and Liyao Tang and Yuqi Liu and Ying-Cong Chen and Sheng-Ju Qian and Xin Wang and Yang You},
  journal={ArXiv},
  year={2025},
  volume={abs/2511.16668},
  url={https://api.semanticscholar.org/CorpusID:283110016}
}

@inproceedings{mmgr,
  title={MMGR: Multi-Modal Generative Reasoning Benchmark and Evaluation},
  author={Ze-Fan Cai and Hao-Yi Qiu and Tian-Yi Ma and Haozhe Zhao and Geng-Ze Zhou and Kung-Hsiang Huang and Ke Wan and Parisa Kordjamshidi and Min-Jia Zhang and Wen Xiao and Jiu-Xiang Gu and Nan-Yun Peng and Jun-Jie Hu},
  year={2025},
  url={https://api.semanticscholar.org/CorpusID:283909173}
}

@article{vbvr,
  title={A Very Big Video Reasoning Suite},
  author={Maijunxian Wang and Rui-Si Wang and Ju-Yi Lin and Ran Ji and Thadd{\"a}us Wiedemer and Qing-Ying Gao and Dezhi Luo and Yaoyao Qian and Lianyu Huang and Ze-Wen Hong and Jia-Hui Ge and Qianli Ma and Hang He and Yi-Fan Zhou and Lingzi Guo and Lantao Mei and Jiacheng Li and Han-Wen Xing and Tian-Qi Zhao and Feng Yu and Wei Xiao and Yi-Zheng Jiao and Jian Hou and Danyang Zhang and Pengcheng Xu and Bo-Yang Zhong and Ze Zhao and Gao-Yun Fang and John Kitaoka and Yile Xu and Hua Xu and Kenton Blacutt and Tin Nguyen and Si-Yuan Song and Haoran Sun and Shao-Zhi Wen and Lin-Yang He and Run-Ming Wang and Yanzhi Wang and Mengyu Yang and Ziqiao Ma and Rapha{\"e}l Milli{\`e}re and Freda Shi and Nuno Vasconcelos and Daniel Khashabi and Alan L. Yuille and Yi-Lun Du and Zi-Ming Liu and Bo Li and Da-Hua Lin and Zi-Wei Liu and Vikash Kumar and Yi-Jiang Li and Lei Yang and Zhongang Cai and Ho-Kin Deng},
  journal={ArXiv},
  year={2026},
  volume={abs/2602.20159},
  url={https://api.semanticscholar.org/CorpusID:285973509}
}

@inproceedings{demystifying,
  title={Demystifying Video Reasoning},
  author={Rui-Si Wang and Zhongang Cai and Fanyi Pu and Ju Xu and Wan-Qi Yin and Maijunxian Wang and Ran Ji and Chen-Yang Gu and Bo Li and Zi-Qi Huang and Ho-Kin Deng and Da-Hua Lin and Zi-Wei Liu and Lei Yang},
  year={2026},
  url={https://api.semanticscholar.org/CorpusID:286584124}
}

@article{vgibench,
  title={VGI-Bench: Probing Visual Intelligence in Video Generation Models},
  author={Xuan He and Cong Wei and Yu-Hao Cheng and Lin Ma and Yuxuan Zhang and Zuo-Jun Li and Yu-Hao Wen and Ji-Ze Jiang and Ze-Ming Liu and Yuren Hao and Song-Cheng Cai and Keming Wu and Peng-Hui Du and Kai Zou and Rui Yang and Chen-Kai Sun and Ke Yang and Ping Nie and Kelsey R. Allen and Cheng-Long Wang and Michel Galley and Jian-Feng Gao and Cheng-Xiang Zhai},
  journal={ArXiv},
  year={2026},
  volume={abs/2608.19583},
  url={https://api.semanticscholar.org/CorpusID:291252440}
}

@article{vbvrpro,
  title={VBVR-Pro: A Scalable and Verifiable Suite for Native Visual Reasoning},
  author={Jun-Hua Xu and Rui-Si Wang and Fanyi Pu and Maijunxian Wang and Ran Ji and Tong-Xi Zhou and Chen-Yang Gu and Jing Zuo and Hong-Wang Xiao and Yin-Bo Geng and Wan-Qi Yin and Wei Chen and Oscar Qian and Zhe Yan and Zi-Ning Huang and Hai-Wen Diao and Liang Pan and Bo Li and Xiang-Yu Fan and Dezhi Luo and Feng Yu and Zeng-Xiao Zhao and Qing-Ying Gao and Ting-Hui Zhu and Yi-Luo Zhang and Jing-Qi Tong and Pin-Yuan Feng and Zheng-Guo Jiang and Le-Tian Wang and Zi-Bo Guo and Ren-Rui Zhang and Jie-Neng Chen and Sonia Joseph and Constantin Venhoff and Saman Motamed and Meng-Zhou Yang and Chandra Sekhar Sripada and Alan L. Yuille and Philip H. S. Torr and Lvmin Zhang and Vikash Kumar and Daniel Khashabi and Nikolaus Kriegeskorte and Rapha{\"e}l Milli{\`e}re and Vincent C. M{\"u}ller and An-Yi Rao and Quan Wang and Zi-Wei Liu and Da-Hua Lin and Lei Yang and Ho-Kin Deng and Zhongang Cai},
  journal={ArXiv},
  year={2026},
  volume={abs/2608.26105},
  url={https://api.semanticscholar.org/CorpusID:291371331}
}

@inproceedings{vwgbench,
  title={From Evaluation to Enhancement: Benchmarking and Improving Think-with-Video Reasoning for Video Generative Models},
  author={Meng Luo and Yi-Chen Liu and Jia-Hao Wang and Yuan-Xing Zhang and Xin Tao and Peng-Fei Wan and Kun Gai and Hao Fei},
  booktitle={European Conference on Computer Vision},
  year={2026},
  url={https://api.semanticscholar.org/CorpusID:291902185}
}

@article{videorlvr,
  title={Video Models Can Reason with Verifiable Rewards},
  author={Ting-Hui Zhu and Sheng Zhang and James Y. Huang and Selena Song and Xiaofei Wen and Yuankai Li and Hoi-Fung Poon and Mu-Hao Chen},
  journal={ArXiv},
  year={2026},
  volume={abs/2605.15458},
  url={https://api.semanticscholar.org/CorpusID:288392337}
}

@article{wanr1,
  title={Wan-R1: Verifiable-Reinforcement Learning for Video Reasoning},
  author={Ming Liu and Yun-Bei Zhang and Shi-Long Liu and Li-Wen Wang and Wen-Sheng Zhang},
  journal={ArXiv},
  year={2026},
  volume={abs/2603.27866},
  url={https://api.semanticscholar.org/CorpusID:286974126}
}

@article{wise,
  title={WISE: A World Knowledge-Informed Semantic Evaluation for Text-to-Image Generation},
  author={Yu-Wei Niu and Mu-Nan Ning and Mengren Zheng and Bin Lin and Peng Jin and Jia-Qi Liao and Chaoran Feng and Kun-Peng Ning and Bin Zhu and Li Yuan},
  journal={ArXiv},
  year={2025},
  volume={abs/2503.07265},
  url={https://api.semanticscholar.org/CorpusID:276929205}
}

@article{risebench,
  title={Envisioning Beyond the Pixels: Benchmarking Reasoning-Informed Visual Editing},
  author={Xiang-Yu Zhao and Pei-Yuan Zhang and Kexian Tang and Xiao-Rong Zhu and Hao Li and Wen-Hao Chai and Zi-Cheng Zhang and Ren-Qiu Xia and Guang-Tao Zhai and Jun-Chi Yan and Hua Yang and Xue Yang and Haodong Duan},
  journal={ArXiv},
  year={2025},
  volume={abs/2504.02826},
  url={https://api.semanticscholar.org/CorpusID:277510499}
}

@article{krisbench,
  title={KRIS-Bench: Benchmarking Next-Level Intelligent Image Editing Models},
  author={Yong-Liang Wu and Zong-Lin Li and Xin-Ting Hu and Xinyu Ye and Xian-Fang Zeng and Gang Yu and Wen-Bo Zhu and Bernt Schiele and Ming-Hsuan Yang and Xu Yang},
  journal={ArXiv},
  year={2025},
  volume={abs/2505.16707},
  url={https://api.semanticscholar.org/CorpusID:278789151}
}

@article{rbenchv,
  title={RBench-V: A Primary Assessment for Visual Reasoning Models with Multi-modal Outputs},
  author={Meng-Hao Guo and Xu Chu and Qian-Ru Yang and Zhe-Han Mo and Yi-Qing Shen and Pei-Pei Li and Xin-Jie Lin and Jin-Nian Zhang and Xin-Sheng Chen and Yi Zhang and Kiyohiro Nakayama and Zheng-Yang Geng and Hou-Wen Peng and Han Hu and Shi-Min Hu},
  journal={ArXiv},
  year={2025},
  volume={abs/2505.16770},
  url={https://api.semanticscholar.org/CorpusID:278788546}
}

@article{t2ireasonbench,
  title={T2I-ReasonBench: Benchmarking Reasoning-Informed Text-to-Image Generation},
  author={Kaiyue Sun and Rongyao Fang and Chengqi Duan and Xian Liu and Xi-Hui Liu},
  journal={ArXiv},
  year={2025},
  volume={abs/2508.17472},
  url={https://api.semanticscholar.org/CorpusID:280711328}
}

@article{mathcanvas,
  title={MathCanvas: Intrinsic Visual Chain-of-Thought for Multimodal Mathematical Reasoning},
  author={Wei-Kang Shi and Aldrich Yu and Rongyao Fang and Houxing Ren and Ke Wang and Ao-Jun Zhou and Chang-Yao Tian and Xin-Yu Fu and Yuxuan Hu and Zi-Mu Lu and Lin-Jiang Huang and Si Liu and Rui Liu and Hong-Sheng Li},
  journal={ArXiv},
  year={2025},
  volume={abs/2510.14958},
  url={https://api.semanticscholar.org/CorpusID:282139547}
}

@inproceedings{mira,
  title={When Visualizing is the First Step to Reasoning: MIRA, a Benchmark for Visual Chain-of-Thought},
  author={Yi-Yang Zhou and Hao-Qin Tu and Zi-Jun Wang and Zehao Wang and Niklas Muennighoff and Fan Nie and Ye-Jin Choi and James Zou and Chao Deng and Shen Yan and Hao-Qi Fan and Ci-Hang Xie and Hua-Xiu Yao and Qinghao Ye},
  booktitle={Computer Vision and Pattern Recognition},
  year={2025},
  url={https://api.semanticscholar.org/CorpusID:282749214}
}

@article{mathgen,
  title={MathGen: Revealing the Illusion of Mathematical Competence through Text-to-Image Generation},
  author={Rui-Yao Liu and Hui Shen and Ping Zhang and Yu-Tzu Hsieh and Yifan Zhang and Jing Xu and Qi Han and Jun-Cheng Li and Jia-Wei Lu and Jian Ma and Jia-Qi Mo and Si-Cheng Chen and Zhen Zhang and Zhong-Wei Wan and Jing Xiong and Xin Wang and Zi-Yuan Liu and Hangrui Cao and Ngai Wong},
  journal={ArXiv},
  year={2026},
  volume={abs/2603.27959},
  url={https://api.semanticscholar.org/CorpusID:286974232}
}

@article{amaze,
  title={Probing Visual Planning in Image Editing Models},
  author={Zhi-Mu Zhou and Yan-Peng Zhao and Qiuyu Liao and Bowen Zhao and Xiaojian Ma},
  journal={ArXiv},
  year={2026},
  volume={abs/2604.22868},
  url={https://api.semanticscholar.org/CorpusID:287777339}
}

@article{wisp,
  title={Image-Space Rule Discovery},
  author={Misora Sugiyama and Toya Oyama and Hirokatsu Kataoka},
  journal={ArXiv},
  year={2026},
  volume={abs/2608.00490},
  url={https://api.semanticscholar.org/CorpusID:290788263}
}

@article{rigbench,
  title={Thinking in Pictures: A Systematic Benchmark for Reasoning-driven Image Generation},
  author={Yu-Tong Liu and Nan Huang and Xu Cao and James M. Rehg},
  journal={ArXiv},
  year={2026},
  volume={abs/2609.02864},
  url={https://api.semanticscholar.org/CorpusID:291615786}
}

@article{solveedit,
  title={SolveEdit: Benchmarking Visual Problem Solving in Generative Models},
  author={Wenjie Shu and Ye-Xin Liu and Harold Haodong Chen and Xue-Rui Qiu and Zehan Wang and Yi-Di Zhang and Yi-Zhan Chen and Zun-Wei Wang and Ming-Hao Liu and Qi Chen and Harry Yang and Xiao-Gang Xu},
  journal={ArXiv},
  year={2026},
  volume={abs/2609.35504},
  url={https://api.semanticscholar.org/CorpusID:292437012}
}

@article{bagel,
  title={Emerging Properties in Unified Multimodal Pretraining},
  author={Chao Deng and De-Yao Zhu and Kun-Chang Li and Chen-Hui Gou and Feng Li and Ze-Yu Wang and Shu Zhong and Wei-Hao Yu and Xiao-Nan Nie and Ziang Song and Guang Shi and Hao-Qi Fan},
  journal={ArXiv},
  year={2025},
  volume={abs/2505.14683},
  url={https://api.semanticscholar.org/CorpusID:278768720}
}

@article{reasonedit,
  title={ReasonEdit: Towards Reasoning-Enhanced Image Editing Models},
  author={Fu-Kun Yin and Shi-Yu Liu and Yu-Cheng Han and Zhi-Bo Wang and Peng Xing and Rui Wang and Wei Cheng and Ying-Ming Wang and Ao-Jie Li and Zixin Yin and Pengtao Chen and Xiangyu Zhang and Da-Xin Jiang and Xian-Fang Zeng and Gang Yu},
  journal={ArXiv},
  year={2025},
  volume={abs/2511.22625},
  url={https://api.semanticscholar.org/CorpusID:283439275}
}

@article{thinkgen,
  title={ThinkGen: Generalized Thinking for Visual Generation},
  author={Si-Yu Jiao and Yi-Heng Lin and Yu-Jie Zhong and Qi She and Wei Zhou and Xiao-Han Lan and Zi-Long Huang and Fei Yu and Ying-Chen Yu and Yun-Qing Zhao and Yao Zhao and Yunchao Wei},
  journal={ArXiv},
  year={2025},
  volume={abs/2512.23568},
  url={https://api.semanticscholar.org/CorpusID:284311474}
}

@article{unireason,
  title={UniReason 1.0: A Unified Reasoning Framework for World Knowledge Aligned Image Generation and Editing},
  author={Dian-Yi Wang and Chaofan Ma and Feng Han and Si-Ze Wu and Wei Song and Yibin Wang and Zhixiong Zhang and Tian-Hang Wang and Siyuan Wang and Zhong-Yu Wei and Jia-Qi Wang},
  journal={ArXiv},
  year={2026},
  volume={abs/2602.02437},
  url={https://api.semanticscholar.org/CorpusID:285271129}
}

@article{unifiedthinker,
  title={Unified Thinker: A General Reasoning Modular Core for Image Generation},
  author={Sa-Shuai Zhou and Qiang Zhou and Jijin Hu and Hanqing Yang and Yue Cao and Junpeng Ma and Yinchao Ma and Jun Song and Tie-Zheng Ge and Cheng Yu and Bo Zheng and Zhou Zhao},
  journal={ArXiv},
  year={2026},
  volume={abs/2601.03127},
  url={https://api.semanticscholar.org/CorpusID:284512783}
}

@article{thinkthengen,
  title={Think-Then-Generate: Reasoning-Aware Text-to-Image Diffusion with LLM Encoders},
  author={Si-Qi Kou and Jia-Chun Jin and Ze-Tong Zhou and Yejin Ma and Yugang Wang and Quan Chen and Peng Jiang and Xiao Yang and Jun Zhu and Kai Yu and Zhijie Deng},
  journal={ArXiv},
  year={2026},
  volume={abs/2601.10332},
  url={https://api.semanticscholar.org/CorpusID:284737629}
}

@article{mmadaparallel,
  title={MMaDA-Parallel: Multimodal Large Diffusion Language Models for Thinking-Aware Editing and Generation},
  author={Ye Tian and Ling Yang and Jiong Yang and An-Ran Wang and Yu Tian and Jia-Ni Zheng and Hao-Cheng Wang and Zhiyang Teng and Zhuo-Chen Wang and Yin-Jie Wang and Yun-Hai Tong and Meng-Di Wang and Xiang-Tai Li},
  journal={ArXiv},
  year={2025},
  volume={abs/2511.09611},
  url={https://api.semanticscholar.org/CorpusID:282991482}
}

@inproceedings{realunify,
  title={RealUnify: Do Unified Models Truly Benefit from Unification? A Comprehensive Benchmark},
  author={Yang Shi and Yuhao Dong and Yue Ding and Yu-Ran Wang and Xuan-Yu Zhu and Sheng Zhou and Wen-Ting Liu and Hao-Chen Tian and Rundong Wang and Huan-Qian Wang and Zu-Yan Liu and Bo-Han Zeng and Rui-Zhe Chen and Qi-Xun Wang and Zhuo-Ran Zhang and Xinlong Chen and Cheng-Zhuo Tong and Bo-Zhou Li and Chao-You Fu and Qiang Liu and Hao-Tian Wang and Wenjing Yang and Yuan-Xing Zhang and Peng-Fei Wan and Yi-Fan Zhang and Ziwei Liu},
  booktitle={Computer Vision and Pattern Recognition},
  year={2025},
  url={https://api.semanticscholar.org/CorpusID:281676318}
}

@inproceedings{unimmmu,
  title={Uni-MMMU: A Massive Multi-discipline Multimodal Unified Benchmark},
  author={Kai Zou and Zi-Qi Huang and Yuhao Dong and Shu-Lin Tian and Dian Zheng and Hong-Bo Liu and Jingwen He and Bin Liu and Yu Qiao and Ziwei Liu},
  booktitle={Annual Meeting of the Association for Computational Linguistics},
  year={2025},
  url={https://api.semanticscholar.org/CorpusID:282102591}
}

@article{v2v,
  title={Beyond Text Prompts: Visual-to-Visual Generation as A Unified Paradigm},
  author={Yao-Fang Liu and Kang-Ning Cui and Meng Chu and Zhaoqing Li and Sui-Yun Zhang and Jean-michel Morel and Xiaodong Cun and Hao-Xuan Che and Rui Liu and Raymond H. Chan},
  journal={ArXiv},
  year={2026},
  volume={abs/2605.12271},
  url={https://api.semanticscholar.org/CorpusID:288258509}
}

@article{kontext,
  title={FLUX.1 Kontext: Flow Matching for In-Context Image Generation and Editing in Latent Space},
  author={Black Forest Labs and Stephen Batifol and A. Blattmann and Frederic Boesel and Saksham Consul and Cyril Diagne and Tim Dockhorn and Jack English and Zion English and Patrick Esser and Sumith Kulal and Kyle Lacey and Yam Levi and Cheng Li and Dominik Lorenz and Jonas Muller and Dustin Podell and Robin Rombach and Harry Saini and Axel Sauer and Luke Smith},
  journal={ArXiv},
  year={2025},
  volume={abs/2506.15742},
  url={https://api.semanticscholar.org/CorpusID:279464475}
}

@article{qwenimage,
  title={Qwen-Image Technical Report},
  author={Chen-Fei Wu and Jiahao Li and Jing-Ren Zhou and Jun-Yang Lin and Kai-Yuan Gao and Kun Yan and Sheng-Ming Yin and Shuai Bai and Xiao Xu and Yi-Lei Chen and Yu-Xiang Chen and Ze-Cheng Tang and Ze-Kai Zhang and Zhengyi Wang and An Yang and Bo-Wen Yu and Chen Cheng and Dayiheng Liu and De-Qing Li and Hang Zhang and Hao Meng and Hui Wei and Ji-Li Ni and Kai Chen and Kuang Cao and Liang Peng and Lin Qu and Minggang Wu and Peng Wang and Shuting Yu and Tingkun Wen and Wen-Sen Feng and Xiao-Xiao Xu and Yi Wang and Yi-Chang Zhang and Yong-An Zhu and Yu-Jian Wu and Yu-Jiao Cai and Ze-Yang Liu},
  journal={ArXiv},
  year={2025},
  volume={abs/2508.02324},
  url={https://api.semanticscholar.org/CorpusID:280422608}
}

@article{hunyuanimage3,
  title={HunyuanImage 3.0 Technical Report},
  author={Si-Yu Cao and Hang-Ting Chen and Peng Chen and Yi-Ji Cheng and Yu-Tao Cui and Xin-Chi Deng and Ying Dong and Kipper Gong and Tian-Peng Gu and Xiu-Sen Gu and Tian-Kai Hang and Duo-Jun Huang and Jie Jiang and Zheng-Kai Jiang and Wei-Jie Kong and Chang-Lin Li and Dong-Hao Li and Jun-Zhe Li and Xin Li and Yang Li and Zhen-Xi Li and Zhi-Min Li and Jia-Xin Lin and Linus and Lucaz Liu and Shu Liu and Song-Tao Liu and Yu Liu and Yu-Hong Liu and Yan-Xin Long and Fan-Bin Lu and Qing-Lin Lu and Yu-Yang Peng and Yuan-Bo Peng and Xiang-Wei Shen and Yi-Xuan Shi and Jia-Le Tao and Yang-Dan Tao and Qi Tian and Peng-Fei Wan and Chun-Yu Wang and Kai Wang and Lei Wang and Lin-Qing Wang and Lucas Wang and Qi-Xun Wang and Wei-Yan Wang and Hao Wen and Bing-Chen Wu and Jian-Bing Wu and Yue Wu and Sen-Hao Xie and Fang Yang and Miles Yang and Xiaofeng Yang and Xuan Yang and Zhan-Tao Yang and Jing-Miao Yu and Zheng Yuan and Chao Zhang and Jian-Wei Zhang and Peizhen Zhang and Shi-Xue Zhang and Tao Zhang and Wei Zhang and Ye-Peng Zhang and Ying-Fang Zhang and Zi-Hao Zhang and Zi-Jian Zhang and Peng-Hao Zhao and Zhi-Yuan Zhao and Xue-Fei Zhe and Jian-Chen Zhu and Zhao Zhong},
  journal={ArXiv},
  year={2025},
  volume={abs/2509.23951},
  url={https://api.semanticscholar.org/CorpusID:281675461}
}

@article{wan,
  title={Wan: Open and Advanced Large-Scale Video Generative Models},
  author={Ang Wang and Bao-Le Ai and Bin Wen and Chao-Jie Mao and Chen-Wei Xie and Di Chen and Feiwu Yu and Hai-Ming Zhao and Jian-Xiao Yang and Jianyuan Zeng and Jiayu Wang and Jing-Feng Zhang and Jing-Ren Zhou and Jinkai Wang and Ji-Xuan Chen and Kai Zhu and Kang Zhao and Keyu Yan and Liang-Hua Huang and Xiaofeng Meng and Ningying Zhang and Pandeng Li and Ping Wu and Rui-Hang Chu and Rui Feng and Shiwei Zhang and Si-Yang Sun and Tao Fang and Tianxing Wang and Tian-Yi Gui and Ting-Yu Weng and Tong Shen and Wei Lin and Wei Wang and Wei Wang and Wen-Chao Zhou and Wente Wang and Wen Shen and Wenyuan Yu and Xianzhong Shi and Xiaomin Huang and Xin Xu and Yan Kou and Yan-Mei Lv and Yifei Li and Yi-Jing Liu and Yiming Wang and Yingya Zhang and Yi-Tong Huang and Yong Li and You Wu and Yu Liu and Yulin Pan and Yun Zheng and Yuntao Hong and Yupeng Shi and Yutong Feng and Zeyinzi Jiang and Zhen Han and Zhi-Fan Wu and Ziyu Liu},
  journal={ArXiv},
  year={2025},
  volume={abs/2503.20314},
  url={https://api.semanticscholar.org/CorpusID:277321639}
}

@article{math,
  title={Measuring Mathematical Problem Solving With the MATH Dataset},
  author={Dan Hendrycks and Collin Burns and Saurav Kadavath and Akul Arora and Steven Basart and Eric Tang and Dawn Xiaodong Song and Jacob Steinhardt},
  journal={ArXiv},
  year={2021},
  volume={abs/2103.03874},
  url={https://api.semanticscholar.org/CorpusID:232134851}
}

@article{gsm8k,
  title={Training Verifiers to Solve Math Word Problems},
  author={Karl Cobbe and Vineet Kosaraju and Mo Bavarian and Mark Chen and Heewoo Jun and Lukasz Kaiser and Matthias Plappert and Jerry Tworek and Jacob Hilton and Reiichiro Nakano and Chris Hesse and John D. Schulman},
  journal={ArXiv},
  year={2021},
  volume={abs/2110.14168},
  url={https://api.semanticscholar.org/CorpusID:239998651}
}

@article{cruxeval,
  title={CRUXEval: A Benchmark for Code Reasoning, Understanding and Execution},
  author={Alex Gu and Baptiste Rozi{\`e}re and Hugh James Leather and Armando Solar-Lezama and Gabriel Synnaeve and Sida Wang},
  journal={ArXiv},
  year={2024},
  volume={abs/2401.03065},
  url={https://api.semanticscholar.org/CorpusID:266844690}
}

@inproceedings{mathverse,
  title={MathVerse: Does Your Multi-modal LLM Truly See the Diagrams in Visual Math Problems?},
  author={Ren-Rui Zhang and Dong-Zhi Jiang and Yichi Zhang and Hao-Kun Lin and Zi-Yu Guo and Peng-Shuo Qiu and Ao-Jun Zhou and Pan Lu and Kai-Wei Chang and Yu Qiao and Peng Gao and Hong-Sheng Li},
  booktitle={European Conference on Computer Vision},
  year={2024},
  url={https://api.semanticscholar.org/CorpusID:268554279}
}

@inproceedings{mathvista,
  title={MathVista: Evaluating Mathematical Reasoning of Foundation Models in Visual Contexts},
  author={Pan Lu and Hritik Bansal and Tony Xia and Jiacheng Liu and Chun-yue Li and Hannaneh Hajishirzi and Hao Cheng and Kai-Wei Chang and Michel Galley and Jian-Feng Gao},
  booktitle={International Conference on Learning Representations},
  year={2023},
  url={https://api.semanticscholar.org/CorpusID:264491155}
}

@article{chartqa,
  title={ChartQA: A Benchmark for Question Answering about Charts with Visual and Logical Reasoning},
  author={Ahmed Masry and Do Xuan Long and Jia Qing Tan and Shafiq R. Joty and Enamul Hoque},
  journal={ArXiv},
  year={2022},
  volume={abs/2203.10244},
  url={https://api.semanticscholar.org/CorpusID:247593713}
}

@article{arc,
  title={On the Measure of Intelligence},
  author={François Chollet},
  journal={ArXiv},
  year={2019},
  volume={abs/1911.01547},
  url={https://api.semanticscholar.org/CorpusID:295413109}
}

@article{lightman,
  title={Let's Verify Step by Step},
  author={Hunter Lightman and Vineet Kosaraju and Yuri Burda and Harri Edwards and Bowen Baker and Teddy Lee and Jan Leike and John D. Schulman and Ilya Sutskever and Karl Cobbe},
  journal={ArXiv},
  year={2023},
  volume={abs/2305.20050},
  url={https://api.semanticscholar.org/CorpusID:258987659}
}

@article{cot,
  title={Chain of Thought Prompting Elicits Reasoning in Large Language Models},
  author={Jason Wei and Xue-Zhi Wang and Dale Schuurmans and Maarten Bosma and Ed H. Chi and F. Xia and Quoc V. Le and Denny Zhou},
  journal={ArXiv},
  year={2022},
  volume={abs/2201.11903},
  url={https://api.semanticscholar.org/CorpusID:246411621}
}

@article{turpin,
  title={Language Models Don't Always Say What They Think: Unfaithful Explanations in Chain-of-Thought Prompting},
  author={Miles Turpin and Julian Michael and Ethan Perez and Sam Bowman},
  journal={ArXiv},
  year={2023},
  volume={abs/2305.04388},
  url={https://api.semanticscholar.org/CorpusID:258556812}
}

@article{lanham,
  title={Measuring Faithfulness in Chain-of-Thought Reasoning},
  author={Tamera Lanham and Anna Chen and Ansh Radhakrishnan and Benoit Steiner and Carson Denison and Danny Hernandez and Dustin Li and Esin Durmus and Evan Hubinger and John Kernion and Kamilė Luko{\vs}iūtė and Karina Nguyen and Newton Cheng and Nicholas Joseph and Nicholas Schiefer and Oliver Rausch and Robin Larson and Sam McCandlish and Sandipan Kundu and Saurav Kadavath and Shannon Yang and Thomas Henighan and Tim Maxwell and Timothy Telleen-Lawton and Tristan Hume and Zac Hatfield-Dodds and Jared Kaplan and Jan Markus Brauner and Sam Bowman and Ethan Perez},
  journal={ArXiv},
  year={2023},
  volume={abs/2307.13702},
  url={https://api.semanticscholar.org/CorpusID:259953372}
}

\clearpage
\appendix

\ifarxiv This appendix \fi gives the prompts (\cref{sup:prompts}), how answers are scored and checked
(\cref{sup:scoring}), the model settings (\cref{sup:models}), per-source results (\cref{sup:persource}), how
answers are extracted from the models' text (\cref{sup:think}), and more example outputs (\cref{sup:gallery}).

\section{Prompts}
\label{sup:prompts}

Every model receives the same fixed prompt per view and task, with no model-specific wording and no prompt
enhancer. The prompts below are verbatim (version 2026-11-14-v2).

\textbf{\direct, Pools A and B.} \textit{``The image shows a problem and an empty box labeled ``Answer''. Solve the
problem and write only the final answer inside the box. Do not change anything else in the image.''}

\textbf{\direct, mazes.} \textit{``Draw the path from the green start cell to the red goal cell as one continuous
blue line that never crosses a wall. Do not change anything else in the image.''}

\textbf{\direct, ARC.} \textit{``The examples show input grids and their output grids, all following one rule. Apply
the same rule to the test input and fill in the empty output grid. Do not change anything else in the image.''}

\textbf{\direct, Queens.} \textit{``Solve the puzzle: place one queen in each row, each column and each colored
region, with no two queens touching, not even diagonally. Mark each queen with a black filled circle in the center
of its square. Do not change anything else in the image.''}

\textbf{\render, Pools A and B.} \textit{``Write exactly ``\{answer\}'' inside the empty box labeled ``Answer''.''}

\textbf{\render, mazes.} \textit{``Draw one continuous blue line from the green start square along these moves, one
square per letter (U up, D down, L left, R right): \{moves\}. Do not change anything else in the image.''}

\textbf{\render, ARC.} \textit{``Fill the empty output grid row by row with these colors: \{color\_rows\}.''}

\textbf{\render, Queens.} \textit{``Draw a black filled circle in the center of these squares, one per row from the
top, giving the column counted from 0 on the left: \{columns\}. Do not change anything else in the image.''}

\textbf{Video models.} The \direct prompt is followed by \textit{``Show the problem being solved step by step. The
final frame must show the completed answer with the rest of the image unchanged.''} We use no negative prompt for
the video models: the default Wan negative prompt penalizes on-screen text, which is what Pool A and B answers are.

\section{Scoring and its checks}
\label{sup:scoring}

\textbf{Pools A and B.} A multimodal reader (Claude Opus~5.5) sees only the output image and transcribes the content
of the box labeled ``Answer'', or writes \texttt{EMPTY}. A rule matcher compares the transcription with the reference:
numbers are compared to the precision of the reference (a reference of 11.8 accepts any value that rounds to it),
units, currency signs and percent signs are normalized, CRUXEval answers are compared as Python literals (type and
value), MIRA letters and clock times exactly, and other expressions symbolically with SymPy. Only when the rules
cannot decide does a yes/no judge (the same model) compare the two; it accepts small drawing glitches in an otherwise
correct answer, but not in CRUXEval literals. A failed generation counts as wrong.

\textbf{Pool C.} Answers are read from pixels with no model in the loop. A maze is solved if the blue pixels cover
exactly the cells of the solution path and cross no wall; an ARC task if every cell of the output grid has the
reference colour; a Queens board if dark marks sit on exactly the solution squares. Partial credit
(\cref{sup:tab:partial}) is used for analysis only.

\textbf{Checks.} Every reference rendering passes its pixel verifier and every unchanged input fails it (600 of 600
each). Of 300 unchanged Pool A and B question images passed through the reader, 299 are transcribed as
\texttt{EMPTY} and none is scored correct. The reader has not been validated against human labels (main paper,
Limitations).

\section{Model settings}
\label{sup:models}

\begin{table*}[t]
\centering\small
\setlength{\tabcolsep}{4pt}
\resizebox{\linewidth}{!}{%
\begin{tabular}{@{}lllll@{}}
\toprule
Model & Checkpoint & Sampling & Output & Text before drawing \\
\midrule
\flux [dev] & \texttt{black-forest-labs/FLUX.1-Kontext-dev} & 28 steps, guidance 2.5 & 1024$^2$ image & none \\
\qwen-2511 & \texttt{Qwen/Qwen-Image-Edit-2511} & 40 steps, true CFG 4.0 & 1024$^2$ image & none \\
\bagel-7B-MoT & \texttt{ByteDance-Seed/BAGEL-7B-MoT} & 50 steps, CFG text 4.0 / image 2.0, & 1024$^2$ image & off; or on, greedy, \\
 & & timestep shift 3.0 & & $\le$1,000 tokens \\
\hunyuan Instruct & \texttt{tencent/HunyuanImage-3.0-Instruct} & 50 steps & input size & trace + rewrite \\
 & & & & (\texttt{think\_recaption}) \\
\wan I2V-A14B & \texttt{Wan-AI/Wan2.2-I2V-A14B-Diffusers} & 40 steps, guidance 3.5 & 81 frames, 624$^2$ & none \\
\vbvr & \texttt{Video-Reason/VBVR-Wan2.2} & 40 steps, guidance 3.5 & 81 frames, 624$^2$ & none \\
\bottomrule
\end{tabular}}
\caption{\textbf{Model settings.} Official weights and model-card settings, seed 0 for every item, prompt enhancers
off. Video models are scored on their last frame and run on the 300-item subset (100 items per pool).}
\label{sup:tab:models}
\end{table*}

\Cref{sup:tab:models} lists the settings. All models run zero-shot with one seed per item. Inputs are
1024$\times$1024; video models receive the input resized to 624$\times$624 (an area of at most 480$\times$832
pixels), and their last frame is scored.

\section{Per-source results}
\label{sup:persource}

\begin{table*}[t]
\centering\scriptsize
\setlength{\tabcolsep}{4pt}
\begin{tabular}{@{}ll ccc cccc ccc@{}}
\toprule
 & & \multicolumn{3}{c}{Pool A} & \multicolumn{4}{c}{Pool B} & \multicolumn{3}{c}{Pool C} \\
\cmidrule(lr){3-5}\cmidrule(lr){6-9}\cmidrule(l){10-12}
Model & View & GSM8K & MATH-500 & CRUXEval & ChartQA & MathVista & MIRA & MathVerse VD & Maze & ARC & Queens \\
\midrule
\multirow{2}{*}{FLUX.1 Kontext [dev]} & \direct & 0.0 & 0.0 & 0.0 & 0.0 & 0.0 & 0.0 & 0.0 & 26.4 & 0.0 & 0.0 \\
 & \render & 89.3 & 75.4 & 21.0 & 39.0 & 61.0 & 44.0 & 16.3 & 2.3 & 0.0 & 0.0 \\
\addlinespace[2pt]
\multirow{2}{*}{Qwen-Image-Edit-2511} & \direct & 0.0 & 0.0 & 0.0 & 0.0$^{*}$ & 0.0 & 2.0 & 0.0 & 27.2 & 0.0 & 0.0 \\
 & \render & 100.0 & 96.0 & 48.0 & 99.0 & 98.0 & 97.0 & 90.0 & 7.9 & 2.7 & 0.0 \\
\addlinespace[2pt]
\multirow{2}{*}{BAGEL-7B-MoT, think off} & \direct & 0.0 & 0.0 & 0.0 & 0.0 & 0.0 & 0.0 & 0.0 & 0.0 & 0.5 & 0.0 \\
 & \render & 92.7 & 66.6 & 18.0 & 90.0 & 98.0 & 95.0 & 74.3 & 0.0$^{*}$ & 1.6 & -- \\
\addlinespace[2pt]
\multirow{2}{*}{HunyuanImage 3.0, think on} & \direct & 20.0 & 21.4 & 6.0 & 16.0 & 20.0 & 4.0 & 15.7 & 32.5 & 0.0 & 0.0 \\
 & \render & 100.0 & 98.9 & 82.0 & 100.0 & -- & -- & 100.0$^{*}$ & -- & -- & -- \\
\bottomrule
\end{tabular}
\caption{\textbf{Solving \vs drawing a given answer, per source} (accuracy in \%, same items in both views; MathVerse: Vision-Dominant version). \bagel with thinking on was not run in \render. The maze \render prompt gives the route as letters, which models write into the maze rather than follow (main paper, \cref{main-sec:render}). $^{*}$\,not all items run or scored; -- not run.}
\label{sup:tab:render}
\end{table*}

\begin{table*}[t]
\centering\small
\setlength{\tabcolsep}{4.5pt}
\begin{tabular}{@{}l ccc ccc ccccc@{}}
\toprule
 & \multicolumn{3}{c}{Pool A difficulty} & \multicolumn{3}{c}{Maze size} & \multicolumn{5}{c}{MathVerse version} \\
\cmidrule(lr){2-4}\cmidrule(lr){5-7}\cmidrule(l){8-12}
Model & easy & med. & hard & 7$\times$7 & 9$\times$9 & 13$\times$13 & TD & TL & VI & VD & VO \\
\midrule
FLUX.1 Kontext [dev] & 0.0 & 0.0 & 0.0 & 81.2 & 1.2 & 0.0 & 0.0 & 0.0 & 0.0 & 0.0 & 0.0 \\
Qwen-Image-Edit-2511 & 0.0 & 0.0 & 0.0 & 54.1 & 24.7 & 5.3 & 0.0 & 0.0$^{*}$ & 0.0$^{*}$ & 0.0 & 0.0$^{*}$ \\
BAGEL-7B-MoT, think off & 0.0 & 0.0 & 0.0 & 0.0 & 0.0 & 0.0 & 0.0 & 0.0 & 0.0 & 0.0 & 0.0 \\
BAGEL-7B-MoT, think on & 0.0 & 0.0 & 0.0 & 1.2 & 0.0 & 0.0 & 0.0 & 0.0 & 0.0 & 0.0 & 0.0 \\
HunyuanImage 3.0, think on & 26.5 & 20.5 & 8.5 & 44.7 & 29.4 & 24.2 & 14.0 & 10.0 & 11.7 & 15.7 & 13.7 \\
Wan 2.2 I2V-A14B & 0.0 & 0.0 & 0.0 & 42.9 & 14.3 & 0.0 & -- & -- & -- & 0.0 & -- \\
VBVR-Wan2.2 & 0.0 & 0.0 & 0.0 & 0.0 & 0.0 & 0.0 & -- & -- & -- & 0.0 & -- \\
\bottomrule
\end{tabular}
\caption{\textbf{\direct accuracy (\%) by difficulty, maze size and MathVerse version} (the numbers behind \cref{main-fig:rq1}). Pool A bins: MATH level, GSM8K solution steps, CRUXEval code length (200 items each). MathVerse: Text-Dominant, Text-Lite, Vision-Intensive, Vision-Dominant, Vision-Only. Video models: 300-item subset (MathVerse VD only). $^{*}$\,not all items scored.}
\label{sup:tab:bins}
\end{table*}

\begin{table}[t]
\centering\small
\setlength{\tabcolsep}{4pt}
\begin{tabular}{@{}llccc@{}}
\toprule
Model & View & Maze & ARC & Queens \\
\midrule
FLUX Kontext & \direct & 0.38 & 0.01 & 0.24 \\
FLUX Kontext & \render & 0.18 & 0.01 & 0.20 \\
Qwen-Edit & \direct & 0.49 & 0.27 & 0.27 \\
Qwen-Edit & \render & 0.28 & 0.39 & 0.27 \\
BAGEL off & \direct & 0.05 & 0.02 & 0.23 \\
BAGEL off & \render & 0.34$^{*}$ & 0.40 & -- \\
BAGEL think & \direct & 0.13 & 0.07 & 0.21 \\
HunyuanImage & \direct & 0.58 & 0.15 & 0.17 \\
HunyuanImage & \render & -- & -- & -- \\
Wan 2.2 & \direct & 0.30 & 0.18 & 0.26 \\
VBVR-Wan & \direct & 0.04 & 0.19 & 0.19 \\
\bottomrule
\end{tabular}
\caption{\textbf{Pool C partial credit} (mean over items). Maze: Jaccard overlap of the drawn and solution path cells; ARC: share of correct output cells; Queens: F1 of the marked squares. Video models: 300-item subset. $^{*}$\,partial coverage.}
\label{sup:tab:partial}
\end{table}

\Cref{sup:tab:render} gives \direct and \render accuracy per source on the same items. For written answers,
every model draws a given answer far more often than it produces one; the exception within Pools A and B is
CRUXEval, whose long Python literals are hard to draw for every model (18--82\%). \Cref{sup:tab:bins} gives the
numbers behind the difficulty, maze-size and MathVerse panels of the main paper. \Cref{sup:tab:partial} gives
partial credit on Pool C: telling a model the ARC colours raises the share of correct cells (\qwen 0.27 to 0.39,
\bagel 0.02 to 0.40) without producing complete grids, while maze partial credit falls in \render for \flux (0.38 to 0.18) and \qwen
(0.49 to 0.28), which write the move letters into the maze.

\section{Answers stated in the models' text}
\label{sup:think}

\begin{table}[t]
\centering\small
\setlength{\tabcolsep}{3.5pt}
\begin{tabular}{@{}llrrrrrr@{}}
\toprule
Model & Pool & $n$ & stated & \cmark/\cmark & \cmark/\xmark & \xmark/\cmark & \xmark/\xmark \\
\midrule
BAGEL think & A & 460 & 459 & 0 & 158 & 0 & 302 \\
 & B & 1,271 & 1,271 & 0 & 318 & 0 & 953 \\
 & A+B & 1,731 & 1,730 & 0 & 476 & 0 & 1255 \\
\addlinespace[2pt]
HunyuanImage & A & 460 & 385 & 88 & 4 & 10 & 358 \\
 & B & 1,271 & 1,141 & 157 & 12 & 27 & 1075 \\
 & A+B & 1,731 & 1,526 & 245 & 16 & 37 & 1433 \\
\bottomrule
\end{tabular}
\caption{\textbf{Answers stated in the model's text (\think) \vs drawn}, counts on Pool A and B items with a numeric reference. ``stated'': items for which the rules extract an answer from the text. Cells: stated answer correct/incorrect, drawing correct/incorrect (an item with no stated answer counts as incorrect).}
\label{sup:tab:think}
\end{table}

For the \think view we use the text that \bagel (thinking on) and \hunyuan produced in the \direct run; no model is
run again. For \bagel, the stated answer is the final answer of the \texttt{<think>} trace, taken from the last
``final answer is $x$'' or ``the answer is $x$'', else the last ``$= x$'' or ``$\approx x$'', else the last number
or number word; candidates that read as prose (``written in the box'') are skipped. For \hunyuan, it is the value
the rewritten instruction (\texttt{<recaption>}) tells the generator to write: a quoted or numeric value after
``number'', ``text'', ``value'' and similar words (``write the number `12'\,'', ``insert the text `216
cm$^2$'\,''), or a quoted value after ``write'', ``insert'' or ``place''. Stated answers are scored by the rule
matcher of \cref{sup:scoring}, on the 1,731 Pool A and B items whose reference is a single number, where the rules
decide without a judge. In a hand check of 18 random extractions (10 for \hunyuan, 8 for \bagel), every extracted
value was the answer the text states. Our rules miss some phrasings (for instance ``the smallest $n$ is 6''), so
the share of correct stated answers is likely an underestimate. \Cref{sup:tab:think} gives the counts.

\section{More example outputs}
\label{sup:gallery}

\begin{figure*}[t]
\centering
\includegraphics[width=\linewidth]{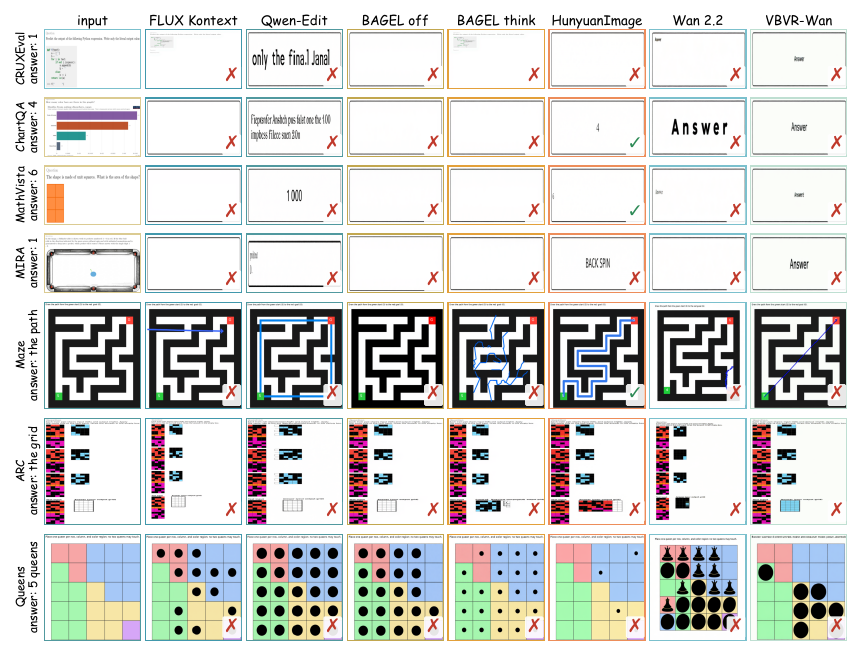}
\caption{\textbf{\direct outputs of all seven models on one item per source type} (items from the 300-item subset
on which every model was run). Pools A and B: the question (left) and each model's answer box; Pool C: the full
output. \cmark/\xmark: scored correct or wrong. Models without a written trace leave the box empty or fill it with
instruction-like or garbled text (\qwen); \hunyuan answers ChartQA, MathVista and the 13$\times$13 maze; no model
solves the ARC task or the Queens board.}
\label{sup:fig:gallery}
\end{figure*}

\Cref{sup:fig:gallery} shows the \direct outputs of every model on seven items. The patterns match the main paper:
models without a written trace mostly leave the box empty or write text that is not an answer, the video models
write the word ``Answer'' into the box in several items, and on Queens most models fill many squares with marks rather than
placing one queen per row.

\end{document}